\documentclass[journal,10pt]{IEEEtran}
\usepackage[T1]{fontenc}
\usepackage{amsmath,amssymb,booktabs,array,graphicx}
\usepackage[table]{xcolor}
\usepackage{tikz}
\definecolor{Teal}{HTML}{2AB7B7}\definecolor{TealD}{HTML}{138A8A}
\definecolor{Coral}{HTML}{F07C6C}\definecolor{CoralL}{HTML}{FCE3DF}\colorlet{CoralD}{Coral!72!black}
\usepackage{pifont}
\definecolor{MarkGreen}{HTML}{1B9E4B}\definecolor{MarkRed}{HTML}{D7301F}
\newcommand{\cmark}{\textcolor{MarkGreen}{\ding{51}}}
\newcommand{\xmark}{\textcolor{MarkRed}{\ding{55}}}
\usepackage{cite}
\usepackage[hidelinks]{hyperref}
\makeatletter
\expandafter\def\expandafter\UrlBreaks\expandafter{\UrlBreaks\do\a\do\b\do\c\do\d\do\e\do\f\do\g\do\h\do\i\do\j\do\k\do\l\do\m\do\n\do\o\do\p\do\q\do\r\do\s\do\t\do\u\do\v\do\w\do\x\do\y\do\z\do\A\do\B\do\C\do\D\do\E\do\F\do\G\do\H\do\I\do\J\do\K\do\L\do\M\do\N\do\O\do\P\do\Q\do\R\do\S\do\T\do\U\do\V\do\W\do\X\do\Y\do\Z\do\0\do\1\do\2\do\3\do\4\do\5\do\6\do\7\do\8\do\9}
\makeatother
\usepackage{enumitem}
\setlist{nosep}
\graphicspath{{figures/}}
\newcommand{\R}{\mathbb{R}}
\title{CURB: A Continual Learning Benchmark for Vehicle Motion Forecasting in Urban Scenarios}
\author{Zirui~Li$^{1,\dagger}$,~\IEEEmembership{Member,~IEEE,} Yunlong~Lin$^{2,3,\dagger}$, Lei~Wei$^{4}$, Shuo~Yang$^{5}$, Haohan~Yang$^{6}$, Xiaocong~Zhao$^{7}$,~\IEEEmembership{Member,~IEEE,} Heye~Huang$^{8}$, Chao~Lu$^{2}$,~\IEEEmembership{Member,~IEEE,} Jianwei~Gong$^{2}$,~\IEEEmembership{Member,~IEEE,} and~Chen~Lv$^{1,*}$,~\IEEEmembership{Senior~Member,~IEEE}%
\thanks{This work was supported by the Nanyang Technological University (NTU) AI-for-X Postdoctoral Fellowship of National Research Foundation (NRF) under Grant 026374-00006.}
\thanks{$^{1}$School of Mechanical and Aerospace Engineering, Nanyang Technological University, Singapore 639798.}
\thanks{$^{2}$School of Mechanical Engineering, Beijing Institute of Technology, Beijing 100081, China.}
\thanks{$^{3}$School of Computation, Information and Technology, Technical University of Munich, 85748 Garching, Germany.}
\thanks{$^{4}$School of Transportation Science and Engineering, State Key Laboratory of Intelligent Transportation System, Beihang University, Beijing 100191, China (e-mail: \texttt{leiwei@buaa.edu.cn}).}
\thanks{$^{5}$School of Automotive Studies, Tongji University, Shanghai 201804, China.}
\thanks{$^{6}$Department of Civil and Environmental Engineering, Samueli School of Engineering, University of California, Los Angeles, CA 90095 USA.}
\thanks{$^{7}$Key Laboratory of Road and Traffic Engineering, Ministry of Education, Tongji University, Shanghai 201804, China.}
\thanks{$^{8}$Korea Advanced Institute of Science and Technology (KAIST), Daejeon 34141, Republic of Korea.}
\thanks{$^{\dagger}$Zirui Li and Yunlong Lin contributed equally to this work.}
\thanks{$^{*}$Corresponding author: Chen Lv (e-mail: \texttt{lyuchen@ntu.edu.sg}).}
}
\begin{document}
\maketitle

\begin{abstract}
A vehicle motion predictor updated with data from a new location can lose accuracy at locations it has already learned. Fixed-split forecasting benchmarks cannot measure this loss, and published continual forecasters differ in predictor, task stream, and metric. We present CURB, a continual learning benchmark for vehicle motion forecasting. CURB separates the data stream, base predictor, continual learning algorithm, and evaluator; it defines a reference stream of eleven locations from the INTERACTION dataset, holds the UQnet endpoint predictor fixed, and re-tests every learned location after each update to build a stage--task error matrix. We benchmark six continual learning algorithms on CURB. Averaged over three runs, their errors at acquisition span only 0.766--0.872 meters, whereas their final errors span 0.844--1.645 meters. The location-resolved matrices show that a single highway merge accounts for 58--70 percent of the net increase in final error for the three methods without an example buffer, and that its error peaks before the final checkpoint. Backward transfer does not separate the two strongest methods, whose order depends on whether it is averaged over stages or taken at the last checkpoint. Across all 24 orders of four road-layout groups, synergetic memory rehearsal attains the lowest final error in 22 orders, whereas the method with the lowest acquisition error changes with the order. CURB therefore reports the stage--task matrix, per-location and intermediate regressions, and the dispersion across runs and orders alongside the final average.
\end{abstract}
\begin{IEEEkeywords}Autonomous driving, benchmark testing, continual learning, vehicle motion forecasting.\end{IEEEkeywords}

\begin{figure*}[!t]
\centering\includegraphics[width=\textwidth]{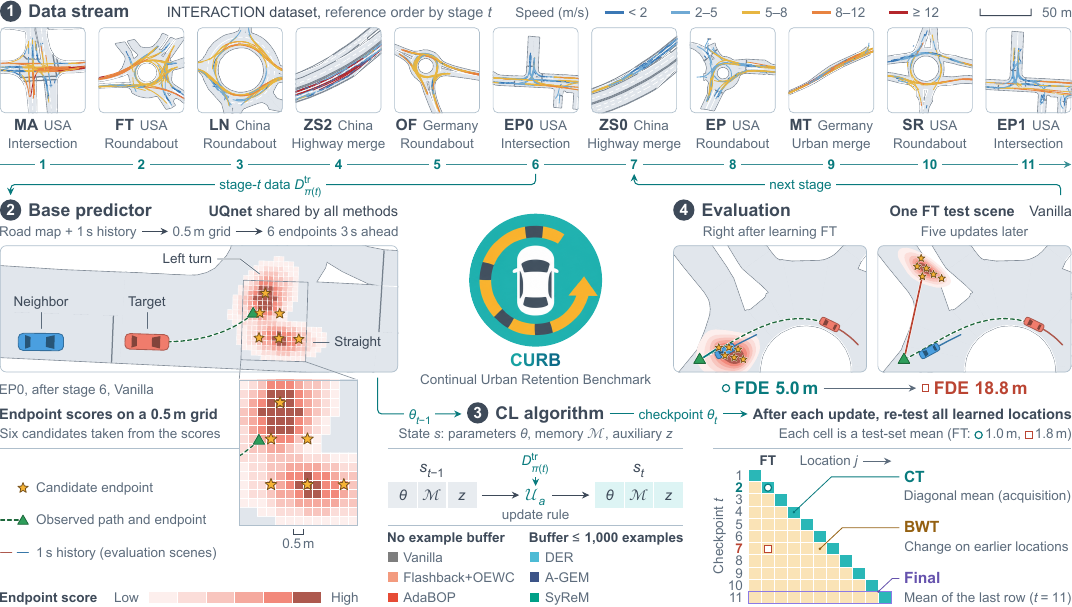}
\caption{Overview of CURB. FDE, CT, and BWT denote final displacement error, current-task error, and backward transfer.}
\label{fig:overview}
\end{figure*}

\section{Introduction}
\label{sec:introduction}
\IEEEPARstart{M}{otion} forecasts tell an automated vehicle where surrounding traffic is likely to go, much as learned world models tell an embodied agent how its surroundings will evolve~\cite{worldmodels}. A forecaster deployed across a road network meets intersections, roundabouts, and merges whose geometry, speeds, and spacing differ, and it must still predict merging traffic on a highway after being updated with observations from a roundabout. Retraining from scratch on all earlier recordings whenever a new location is added is costly, and storage or privacy limits can prevent keeping those recordings~\cite{driversurvey,clsurvey}. The deployed model is therefore updated with the new data, and the update can degrade forecasts at locations the model has already learned. End-to-end driving systems are likewise refined from closed-loop experience~\cite{agentmot,rosedrive}, and fine-tuning a driving policy for one situation can weaken it in others~\cite{drivesurgeon,selfreg}. Standard benchmarks such as Argoverse, Argoverse~2, and the Waymo Open Motion Dataset rank predictors on a fixed test set~\cite{argoverse,argoverse2,waymomotion} and cannot reveal this loss.

Continual learning (CL) studies learning from a sequence of tasks under restricted access to earlier data~\cite{cltypes,clsurvey}. Continual forecasters already preserve earlier knowledge through generative replay~\cite{cgm,genreplay}, selectively rehearsed examples~\cite{dgsm,syrem,h2c}, and brain-inspired complementary memories~\cite{dualls,biomem}. Published evaluations of these methods, however, differ in predictor, task stream, memory capacity, and metric. Errors compared across papers therefore mix the effect of the update rule with those of the predictor and of the sequence of environments.

Even with a common predictor, a comparison depends on when, where, and how each location is tested. A predictor can achieve a low error when it first learns a location and lose that accuracy over later updates, and a large improvement from a poor initial fit can still leave the final error high. This distinction between acquisition and retention is central to CL evaluation~\cite{gem,rwalk}, yet an average over locations at the final checkpoint hides both. Multimodal forecasts add a choice of metric. One candidate endpoint can lie close to the observed destination while the other five fall on a different road branch, so a minimum-over-candidates error and a candidate-wise miss rate can score the same forecast very differently. A benchmark for continual forecasting must therefore tie every score to a test location, a training checkpoint, and an explicit metric.

We present CURB (Continual Urban Retention Benchmark), a benchmark that makes these three choices explicit. Its four modules separate the data stream, base predictor, CL algorithm, and evaluator (Fig.~\ref{fig:overview}), following the modular organization of CL libraries~\cite{avalanche}. The main experiment holds the UQnet endpoint predictor~\cite{uqnet} fixed and compares six algorithms that cover parameter regularization, update projection, experience replay, and memory-gradient constraints on an eleven-location stream from the INTERACTION dataset~\cite{interaction,syrem}. After every update, the evaluator re-tests all locations, so acquisition, subsequent change, and final accuracy are read from the same checkpoint-by-task error matrix. A reanalysis of a companion experiment on four road-layout groups~\cite{taskorder}, which covers all 24 presentation orders, separates variation across task orders from variation across training runs.

In the main experiment, the acquisition errors of the six algorithms span 0.106~m, whereas their final errors span 0.801~m. For the three methods without an example buffer, the losses concentrate at a highway merge and peak before the final checkpoint. The main contributions are as follows.
\begin{itemize}[leftmargin=*]
\item \emph{Problem formulation.} We state continual motion forecasting as a protocol: a sequential update under a memory budget, a tolerance on regression at earlier locations, and a stage--task error matrix that keeps the identity of each tested location and checkpoint. Acquisition, retention, and final error are read from this matrix.
\item \emph{Benchmark and comparison.} We build CURB, a modular benchmark with a reference stream, a common predictor, and six representative algorithms. Task-resolved matrices, location-level diagnostics, and matched scenes trace losses to specific updates and locations.
\item \emph{Evaluation guidance.} We show that acquisition, backward transfer, and final error rank the methods differently, separate the variance contributed by training runs from that contributed by task orders, and discuss what the results imply for updating forecasters in deployment.
\end{itemize}

The remainder of the paper is organized as follows. Section~\ref{sec:related} reviews related work. Sections~\ref{sec:formulation} and~\ref{sec:benchmark} formulate the problem and describe the benchmark, and Section~\ref{sec:setup} details the experimental setup. Section~\ref{sec:experiments} reports the results, Section~\ref{sec:discussion} discusses their implications, and Section~\ref{sec:conclusion} concludes the paper.

\section{Related Work}
\label{sec:related}
\subsection{Motion Forecasting Benchmarks and Distribution Shift}
Large forecasting benchmarks fix their training and test splits and rank predictors by displacement and miss metrics on held-out scenes~\cite{argoverse,argoverse2,waymomotion}. The INTERACTION dataset adds semantic maps and highly interactive maneuvers recorded at intersections, roundabouts, and merges in several countries~\cite{interaction}. Lane-graph encoders and query-based multimodal decoders have steadily reduced the errors on such benchmarks~\cite{lanegcn,mtr}, and joint metrics extend the evaluation to the consistency of multi-agent predictions~\cite{jointmetrics}. Other protocols examine change across domains or over time. Shifts evaluates robustness to geographic and weather shifts without updating the model~\cite{shifts}, and streaming and continuous-driving formulations follow a predictor across successive observations of the same traffic scene~\cite{streaming,realmotion}. StreamDriveBench questions multimodal language models about one driving event from its past, its near future, and the moment it becomes observable~\cite{streamdrivebench}. In all of these protocols the model is scored on its current test distribution. None of them re-tests earlier environments after the model has been updated on new ones.

\subsection{Continual Learning for Motion Forecasting}
Continual driver behavior learning frames forecasting for connected and automated vehicles as lifelong adaptation to changing traffic~\cite{driversurvey}. Early continual forecasters replayed generated rather than stored data. Conditional generative memory synthesizes earlier interactions for multi-agent behavior prediction~\cite{cgm}, and a generative-replay framework supports lifelong vehicle trajectory prediction across scenarios~\cite{genreplay}. Memory-based methods store selected observations instead. Dynamic gradient scenario memory organizes them by traffic divergence~\cite{dgsm}, synergetic memory rehearsal (SyReM) combines selective rehearsal with a memory-gradient constraint~\cite{syrem}, H2C combines diversity-based selection with equiprobable sampling~\cite{h2c}, and Dual-LS coordinates short- and long-term memories~\cite{dualls}. BioMeM pairs pattern separation, which keeps stored memories diverse, with pattern completion, which retrieves the memories relevant to the current task~\cite{biomem}. Other work removes explicit task boundaries~\cite{taskfree}, learns representations for selecting buffer contents~\cite{cmp}, or expands a predictor across domains~\cite{decode}. For a fixed set of four road-layout groups, a companion study finds that the task order, mainly through its first task, accounts for most of the variation in current-task error and backward transfer~\cite{taskorder}.

\subsection{Evaluation Protocols for Continual Learning}
Lopez-Paz and Ranzato defined backward and forward transfer from a matrix of test scores recorded after each training stage~\cite{gem}, and Chaudhry~\emph{et al.} separated forgetting from intransigence, the inability to learn a new task~\cite{rwalk}. Task-, domain-, and class-incremental scenarios differ in what the model must infer at test time~\cite{cltypes}, and libraries such as Avalanche treat the stream, the learning strategy, and the evaluator as interchangeable modules~\cite{avalanche}. Evaluating after every training iteration rather than only at task boundaries reveals a stability gap, a transient loss of earlier performance when a new task begins~\cite{stabilitygap}. For automated driving, CLAD defines continual classification and object-detection benchmarks from driving imagery~\cite{clad}, and ContinualDrive trains a deployed planner on successive groups of scenarios and compares each checkpoint with the deployed one in open- and closed-loop tests~\cite{continualdrive}. These protocols supply the matrix and modular conventions that we adopt, but they evaluate classification, detection, or ego-vehicle planning. Motion forecasting instead outputs several candidate endpoints for one future, which minimum-over-candidates and candidate-wise measures score differently, and its tasks are locations with different road geometry and traffic. We adapt the stage--task protocol to this setting and examine how the tested checkpoint, location, and metric change method rankings.

\section{Problem Formulation}
\label{sec:formulation}
A continual forecasting result is interpretable only when its protocol fixes what is predicted, what the learner may keep from earlier locations, and when each location is tested again. This section defines these three elements and the objective that links them.

\subsection{Forecasting Task and Predictor}
Let $x=(H^{\mathrm{tar}},H^{\mathrm{nbr}},M)$ collect the observed motion history of a target vehicle, the available histories of its neighbors, and the local road map. Its future trajectory is $y=(p_1,\ldots,p_F)$, where $p_\ell\in\R^2$ is the target position at future step $\ell$ and $F$ is the forecasting horizon. The endpoint predictor studied here outputs $K$ candidate final positions,
\begin{equation}
 f_\theta(x)=\{\hat p_F^{(1)},\ldots,\hat p_F^{(K)}\},
 \label{eq:predictor}
\end{equation}
with $K=6$ in the reference protocol. A candidate set can represent alternative maneuvers, such as continuing around a roundabout or taking an exit.

Task $i$ is the joint distribution $P_i(x,y)$ observed at one location, with a training set $D_i^{\rm tr}$ and a held-out test set $D_i^{\rm te}$. All tasks share the observation format, prediction target, and horizon. Locations may differ in the distribution of observed scenes, $P_i(x)$, in future motion given similar scenes, $P_i(y\mid x)$, or in both. This is the domain-incremental setting~\cite{cltypes}: one predictor serves every location and receives no task label at test time.

\subsection{Sequential Update Under Limited Historical Access}
For a permutation $\pi$ of $T$ tasks, stage $t$ presents the training set of task $\pi(t)$. Let $s_t=(\theta_t,\mathcal M_t,z_t)$ denote the learner state at the end of stage $t$. It comprises the predictor parameters $\theta_t$, a memory $\mathcal M_t$ of retained examples, and other persistent state $z_t$, such as optimizer moments, parameter-importance estimates, or projection statistics. Algorithm $a$ updates the state as
\begin{equation}
 s_t=\mathcal U_a(s_{t-1},D_{\pi(t)}^{\rm tr},\xi_t),\quad
 |\mathcal M_t|\leq B_a ,
 \label{eq:update}
\end{equation}
where $\xi_t$ collects run-specific randomness and $B_a$ is the example capacity of the algorithm. Retention therefore concerns the whole state, not only the weights. The capacity $B_a$ counts stored examples, whereas auxiliary state, such as importance estimates or projection bases, belongs to $z_t$. Within a stage, the reference protocol presents each new training example once. Earlier examples can be revisited only if they were retained in $\mathcal M_t$, and replaying them adds training exposure. The stream marks stage boundaries, which an algorithm may use, for example, to consolidate parameter importance.

\subsection{Acquisition and Retention Objective}
\begin{figure*}[!t]
\centering\includegraphics[width=\textwidth]{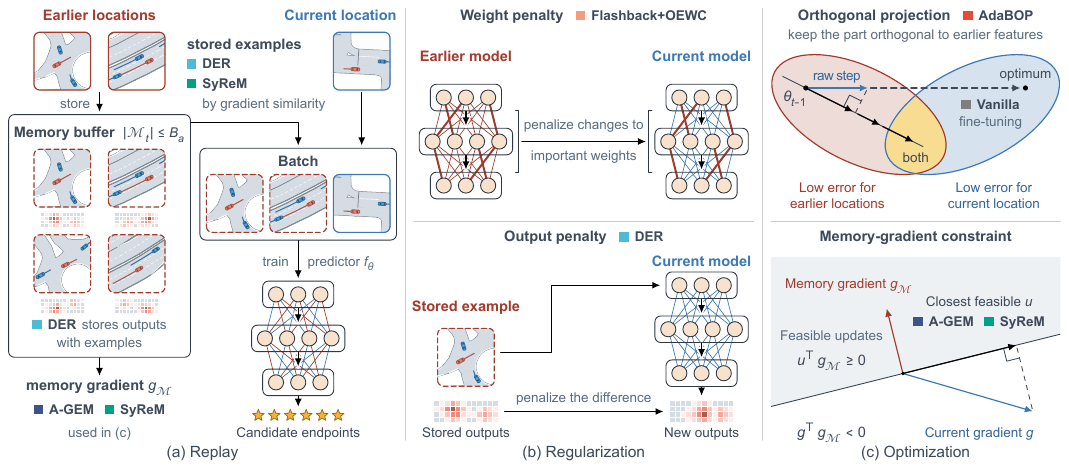}
\caption{Replay, regularization, and optimization mechanisms for continual motion forecasting. Drawing style adapted from~\cite{clsurvey}.}
\label{fig:families}
\end{figure*}

For a per-case error $e$, the risk of task $i$ is $\mathcal J_i(\theta)=\mathbb E_{(x,y)\sim P_i}[e(f_\theta(x),y)]$. A conceptual objective at stage $t$ is
\begin{equation}
 \begin{aligned}
 \min_{\theta_t,\,\mathcal M_t}\;&\mathcal J_{\pi(t)}(\theta_t)\\
 \text{s.t.}\;&\mathcal J_{\pi(j)}(\theta_t)\leq\mathcal J_{\pi(j)}(\theta_j)+\epsilon_j,\quad j<t,\\
 &|\mathcal M_t|\leq B_a,
 \end{aligned}
 \label{eq:objective}
\end{equation}
where $\epsilon_j\geq 0$ is the regression tolerated on the location learned at stage $j$, relative to its accuracy at acquisition. During stage $t$, the update observes only $D_{\pi(t)}^{\rm tr}$ and $s_{t-1}$, so the earlier risks and their reference values are unavailable. Replay estimates the earlier risks from stored examples, regularization penalizes changes to important parameters or to stored outputs, and gradient constraints enforce a first-order version of the inequalities~\cite{gem,agem} (Fig.~\ref{fig:families}).

The objective and the constraints can each be met without the other. A learner that stops adapting satisfies every constraint while failing the objective, whereas a learner that fits each new location well may violate the constraints of earlier locations. The benchmark therefore measures acquisition and retention as distinct quantities.

\subsection{Stage--Task Error Matrix}
After each stage, the evaluator applies the resulting checkpoint to the fixed test set of every task. For a given method, order, and run, it records
\begin{equation}
 R_{t,j}^{e}=\frac{1}{|D_{\pi(j)}^{\rm te}|}
 \sum_{(x,y)\in D_{\pi(j)}^{\rm te}}
 e(f_{\theta_t}(x),y).
 \label{eq:matrix}
\end{equation}
Row $t$ describes one checkpoint across locations, and column $j$ follows the location presented at stage $j$. The diagonal entry $R_{j,j}^{e}$ estimates the acquisition risk in~\eqref{eq:objective}, the difference $R_{t,j}^{e}-R_{j,j}^{e}$ for $t>j$ is the empirical regression that its constraints bound, and the last row gives the accuracy after the full stream. Entries with $j>t$ record the error at a location before it has been learned. A fixed location occupies different columns in different permutations, so columns must be matched by task identity for a location-specific comparison across orders.

\section{Benchmark Design}
\label{sec:benchmark}
\begin{figure*}[!t]
\centering\includegraphics[width=\textwidth]{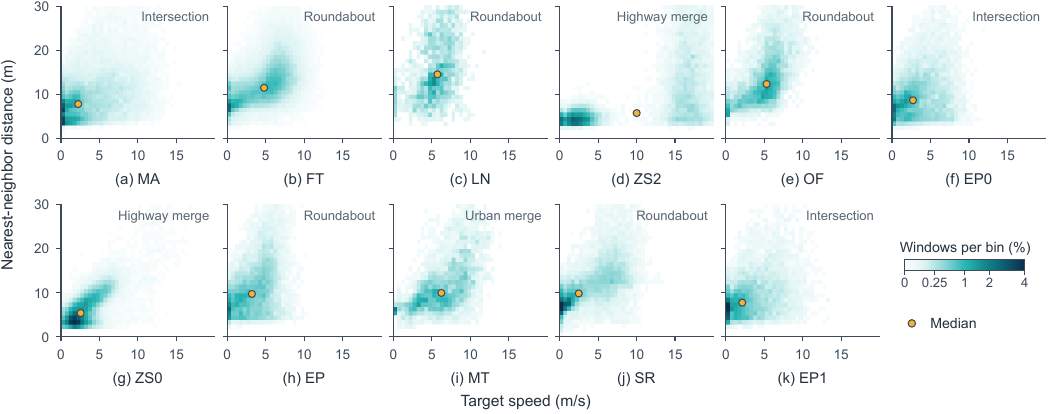}
\caption{Joint distributions of target speed and nearest-neighbor distance at the eleven reference locations.}
\label{fig:distribution}
\end{figure*}

\subsection{Modular Organization}
The benchmark has four components (Fig.~\ref{fig:overview}). Their interfaces specify which quantities remain fixed when a learning algorithm or a task order changes.
\begin{itemize}[leftmargin=*]
\item \emph{Data stream.} A task manifest maps each location to its training observations and test partition. The stream presents the training partitions in a prescribed order and records the identity of the location at each stage. Fig.~\ref{fig:overview} lists the reference order.
\item \emph{Base predictor.} UQnet encodes the local road network and agent histories, scores candidate endpoint locations on a spatial grid with 0.5-m cells, and extracts six candidates from the score field~\cite{uqnet,syrem}. Every method uses 1~s of motion history, sampled at 10~Hz, to predict the position 3~s ahead.
\item \emph{Continual learning algorithm.} An update rule trains the predictor on incoming examples, chooses which information to retain, and uses it during later updates. Fig.~\ref{fig:families} groups the available mechanisms by the operation they perform.
\item \emph{Evaluation.} After each task, the evaluator tests the updated predictor on fixed held-out scenes. It stores one matrix per error metric, method, order, and run, preserving the task and checkpoint identities needed for comparisons.
\end{itemize}

\subsection{Task Construction and Distribution Characterization}
\label{sec:data}
The INTERACTION dataset provides trajectories and semantic road maps recorded in several countries at locations with crossing, merging, and circulating traffic~\cite{interaction}. The reference stream follows the eleven-location sequence of Lin \emph{et al.}~\cite{syrem}, with sites in the United States, China, and Germany (Table~\ref{tab:tasks}). MA, EP0, and EP1 are intersections, and FT, LN, OF, EP, and SR are roundabouts in the road-layout grouping of~\cite{taskorder}. The remaining three are merges, of which ZS2 and ZS0 lie on a highway.

\begin{table}[!t]
\centering
\caption{Locations of the Reference Stream}
\label{tab:tasks}
\footnotesize\setlength{\tabcolsep}{3pt}
\begin{tabular*}{\columnwidth}{@{\extracolsep{\fill}}clllrr@{}}\toprule
Stage & Site & Country & Layout & Train & Test\\\midrule
1 & MA & USA & Intersection & \cellcolor{Teal!46}33,456 & 1,178\\
2 & FT & USA & Roundabout & \cellcolor{Teal!58}66,256 & 2,452\\
3 & LN & China & Roundabout & \cellcolor{Teal!8}3,400 & 238\\
4 & ZS2 & China & Highway merge & \cellcolor{Teal!33}15,400 & 1,043\\
5 & OF & Germany & Roundabout & \cellcolor{Teal!22}7,904 & 568\\
6 & EP0 & USA & Intersection & \cellcolor{Teal!25}9,136 & 556\\
7 & ZS0 & China & Highway merge & \cellcolor{Teal!47}35,512 & 1,084\\
8 & EP & USA & Roundabout & \cellcolor{Teal!30}12,256 & 433\\
9 & MT & Germany & Urban merge & \cellcolor{Teal!16}5,380 & 343\\
10 & SR & USA & Roundabout & \cellcolor{Teal!32}13,748 & 552\\
11 & EP1 & USA & Intersection & \cellcolor{Teal!26}10,048 & 297\\\bottomrule
\end{tabular*}
\par\smallskip\parbox{\columnwidth}{\footnotesize Counts follow~\cite{syrem}; test cases are held out from the validation split of the INTERACTION dataset. Training-count shading is logarithmic.}
\end{table}

Table~\ref{tab:tasks} lists the case counts of the published protocol~\cite{syrem}. The locations differ in size by a factor of almost 20 in training data, from 3,400 cases at LN to 66,256 at FT. A road-layout label, however, gives little indication of how vehicles move at a site. Fig.~\ref{fig:distribution} therefore pairs the speed of the target vehicle with its Euclidean distance to the nearest neighboring agent, both taken from the last 0.1-s step of the observed history. A training window is eligible if it contains at least one neighbor, and each eligible window contributes one pair. Of the 212,459 training windows (at most seven per location fewer than in Table~\ref{tab:tasks}), 205,361 are eligible. Each panel of Fig.~\ref{fig:distribution} shows the percentage of a location's eligible windows in bins of 0.5~m/s and 1~m, together with the median, so that sites of different sizes share a common scale.

The profiles separate locations that share a layout label. ZS2 is the only location where about half of the eligible windows (49.7\%) have target speeds of at least 12~m/s, compared with at most 1.2\% at any other location. Almost all of its remaining windows lie below 6~m/s, so its distribution has two separate modes and its median speed of 10.01~m/s falls between them. ZS0, the other highway merge, has a similar median nearest-neighbor distance (5.41 versus 5.76~m) but a median speed of only 2.56~m/s. Among the roundabouts, the median separation ranges from 9.75~m at EP to 14.54~m at LN. These profiles characterize the inputs at each location, and Section~\ref{sec:discussion} relates them to the observed losses.

\subsection{Continual Learning Algorithms}
Table~\ref{tab:baselines} compares the mechanisms that distinguish the six algorithms in the main experiment. Replay denotes the use of stored examples during an update, including the calculation of a reference gradient. The remaining columns identify matching of stored model responses, importance-weighted parameter penalties, projection of an update, and content-dependent retrieval of examples. Projection can act on a reference memory gradient or on a feature subspace.

\begin{table}[!t]
\centering
\caption{Modeling Mechanisms of the Six Benchmark Algorithms}
\label{tab:baselines}
\footnotesize\setlength{\tabcolsep}{2pt}\renewcommand{\arraystretch}{1.15}
\begin{tabular*}{\columnwidth}{@{\extracolsep{\fill}}lccccc@{}}\toprule
Method & Replay & \shortstack{Stored\\output} & \shortstack{Weight\\penalty} & \shortstack{Update\\projection} & \shortstack{Selective\\retrieval}\\\midrule
Vanilla & \xmark & \xmark & \xmark & \xmark & \xmark\\
Flashback+OEWC & \xmark & \xmark & \cmark & \xmark & \xmark\\
AdaBOP & \xmark & \xmark & \xmark & \cmark & \xmark\\
DER & \cmark & \cmark & \xmark & \xmark & \xmark\\
A-GEM & \cmark & \xmark & \xmark & \cmark & \xmark\\
SyReM & \cmark & \xmark & \xmark & \cmark & \cmark\\\bottomrule
\end{tabular*}
\par\smallskip\parbox{\columnwidth}{\footnotesize \cmark\ mechanism used; \xmark\ not used.}
\end{table}

\emph{Updates without an example buffer.} Vanilla fine-tunes UQnet on the current data and serves as the reference for sequential learning. Flashback+OEWC combines bidirectional regularization~\cite{flashback} with online elastic weight consolidation (OEWC), which penalizes movement of parameters important for earlier tasks~\cite{ewc,progress}. AdaBOP uses feature correlations to balance orthogonal projection against adaptation to incoming data~\cite{adabop}. Both methods keep information about earlier stages in their persistent state $z_t$ rather than in stored examples.

\emph{Updates with an example buffer.} Dark experience replay (DER) stores earlier model responses with the examples that produced them and matches them during later updates, which constrains the predictor in output space~\cite{der}. Averaged gradient episodic memory (A-GEM) uses a sampled memory gradient $g_{\mathcal M}$ to check the current gradient $g$~\cite{agem}. When the two conflict, A-GEM takes the closest direction $u$ that satisfies $u^\top g_{\mathcal M}\geq 0$. The constraint acts on a first-order approximation of the sampled memory loss and does not bound the error of any individual location. SyReM combines a memory-gradient constraint with selective rehearsal, which replays the stored examples whose loss gradients are most similar to those of recently observed data~\cite{syrem}.

\subsection{Evaluation Metrics}
\label{sec:metrics}
\emph{Endpoint prediction.} The minimum final displacement error over the $K=6$ candidates, denoted $\mathrm{minFDE@6}$ and abbreviated FDE throughout, is measured in meters. For one test case,
\begin{equation}
 e_{\rm FDE}=\min_{1\le k\le K}\|\hat p_F^{(k)}-p_F\|_2 .
 \label{eq:fde}
\end{equation}
The miss rate (MR) of the reference protocol uses a rectangular tolerance around the observed endpoint~\cite{syrem}. Let $e_{\rm lat}^{(k)}$ and $e_{\rm lon}^{(k)}$ be the lateral and longitudinal errors of candidate $k$, in meters. The lateral tolerance is 1~m. For a target speed $v$ in m/s, the longitudinal tolerance in meters is
\begin{equation}
 \tau(v) =
 \begin{cases}
 1,&v<1.4,\\
 1+(v-1.4)/9.6,&1.4\leq v\leq 11,\\
 2,&v>11 ,
 \end{cases}
\end{equation}
which equals the speed-scaled 3-s longitudinal threshold of the Waymo Open Motion Dataset~\cite{waymomotion}; that benchmark also scales the lateral threshold. The reference protocol counts the percentage of candidates that miss,
\begin{equation}
 e_{\rm MR}=\frac{100}{K}\sum_{k=1}^{K}\mathbf 1\!\left\{
 |e_{\rm lat}^{(k)}|>1\ \lor\ |e_{\rm lon}^{(k)}|>\tau(v)\right\},
 \label{eq:mr}
\end{equation}
whereas a per-case miss rate records a miss only when no candidate lies within the tolerance~\cite{waymomotion}. A task score is the arithmetic mean over its test cases. For example, one exact candidate and five outside the rectangle give an FDE of zero, no per-case miss, and a candidate-wise MR of 83.3\%. Neither measure weights candidates by their predicted probabilities. The MR values reported in this paper are per-case rates recorded in the runs (Section~\ref{sec:records}), not the candidate-wise rate of~\eqref{eq:mr}.

\begin{figure}[!t]
\centering\includegraphics[width=\columnwidth]{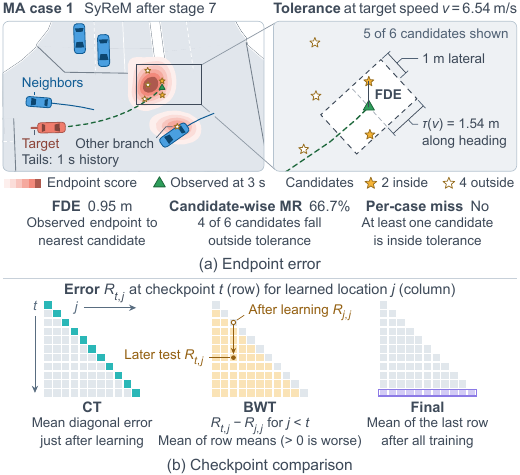}
\caption{Endpoint errors and checkpoint comparisons for CT, BWT, and Final.}
\label{fig:metric_guide}
\end{figure}

\emph{Continual learning.} For either endpoint metric, write $R=R^e$ from~\eqref{eq:matrix}. Three statistics summarize the learning history, following the reference protocol~\cite{syrem}:
\begin{align}
 \mathrm{CT} &= T^{-1}\sum_{j=1}^{T}R_{j,j}, \label{eq:ct}\\
 \mathrm{Final} &= T^{-1}\sum_{j=1}^{T}R_{T,j}, \label{eq:final}\\
 \mathrm{BWT} &= \frac{1}{T-1}\sum_{t=2}^{T}\frac{1}{t-1}
         \sum_{j=1}^{t-1}\big(R_{t,j}-R_{j,j}\big). \label{eq:bwt}
\end{align}
The current-task error (CT) measures how accurately the predictor fits a location by the end of its training stage. Final measures the average absolute error across locations after the entire sequence. The stage-averaged backward transfer (BWT) averages the changes on earlier locations, first within each stage and then across stages. Because $R$ records errors, a positive BWT denotes deterioration and a negative one improvement. BWT is in meters for FDE and in percentage points for MR. The endpoint measures compare the candidates of one scene, whereas the continual-learning measures in Fig.~\ref{fig:metric_guide} compare errors across tasks and checkpoints.

The three summaries answer different questions even for the same error metric. The original definition of backward transfer~\cite{gem} uses only the last checkpoint,
\begin{equation}
 \mathrm{BWT}_T=\frac{1}{T-1}\sum_{j<T}(R_{T,j}-R_{j,j})
 =\frac{T}{T-1}\big(\mathrm{Final}-\mathrm{CT}\big).
 \label{eq:finalchange}
\end{equation}
A method can therefore show a large improvement simply because it started from a high error. The stage average in~\eqref{eq:bwt} also counts intermediate losses that have disappeared by the final checkpoint, and it weights the first diagonal entries most heavily. We retain the full matrices so that each of these effects can be inspected on individual locations.

\section{Experimental Setup}
\label{sec:setup}
\subsection{Implementation and Runs}
All six algorithms train the same UQnet configuration. The reference protocol~\cite{syrem} presents each training stream once and uses the Adam optimizer with a learning rate of $10^{-3}$ and a batch size of 8. DER, A-GEM, and SyReM store at most 1,000 examples, 0.47\% of the training cases in Table~\ref{tab:tasks}, and the other three methods store none. Each method has three runs on the reference stream (runs 0, 1, and 2), and each run yields an FDE matrix and an MR matrix. The runs of Vanilla, Flashback+OEWC, AdaBOP, and DER also serve as the baselines of BioMeM~\cite{biomem}.

Scores are computed within each run before averaging across runs, and tasks receive equal weight regardless of their test-set size. Error bars and $\pm$ values are sample standard deviations over the three runs and describe run-to-run variability. Run indices are not seed-matched across methods.

\subsection{Location Sequence and Miss Rate of the Runs}
\label{sec:records}
The MR matrices identify the evaluated test sets. For each matrix column, the smallest integer denominator consistent with all eleven recorded MR percentages equals the published test count of MA, FT, LN, ZS2, OF, and EP0 at positions 1--6 in all 18 runs. At positions 7--11, 16 runs match GL (an intersection not listed in Table~\ref{tab:tasks}), ZS0, EP, MT, and SR, the order of the public SyReM code, whereas run~0 of A-GEM and of SyReM matches the reference stream. The later Vanilla checkpoint in Fig.~\ref{fig:overview} therefore follows GL rather than ZS0. EP appears with 432 cases and EP1 with 296, one case fewer than in Table~\ref{tab:tasks} each. The empirical figures therefore label positions 7--11 by index (T7--T11), and location-specific statements use positions 1--6.

The same denominators show that MR is a per-case rate. Every value at positions 1--6 is an integer multiple of $100/n$ for the test count $n$, whereas the candidate-wise percentage in~\eqref{eq:mr} would generally give multiples of $100/(6n)$. The values are consistent with the public SyReM evaluator, which counts a miss when the nearest candidate lies more than 2~m from the observed endpoint.

\subsection{Companion Order Experiment}
The order study reanalyzes the existing runs of Li \emph{et al.}~\cite{taskorder}, which use the same UQnet predictor and pool twelve subsets of the INTERACTION dataset into urban merging (A, MT), highway merging (B, ZS0 and ZS2), intersections (C, MA, GL, EP0, and EP1), and roundabouts (D, EP, SR, FT, OF, and LN). Vanilla, DER, SyReM, and gradient scenario memory (GSM), the equal-allocation variant of dynamic gradient scenario memory~\cite{dgsm}, are trained on all $4!=24$ orders with three runs per order, for a total of 288 runs. The memory-based methods store up to 2,000 examples. FDE in this experiment is the minimum endpoint error reported by its evaluator, whose candidate count is not stored with the runs. We average runs within each order and weight the orders equally. The task definitions, comparator set, and buffer capacity differ from those of the main experiment, so the two experiments are reported separately. Li \emph{et al.}~\cite{taskorder} analyze these runs in detail; here they test whether the rankings by CT, BWT, and Final are stable across task orders. Some of the authors developed SyReM, GSM, H2C, Dual-LS, and BioMeM and conducted the order study.

\begin{figure*}[!t]
\centering\includegraphics[width=\textwidth]{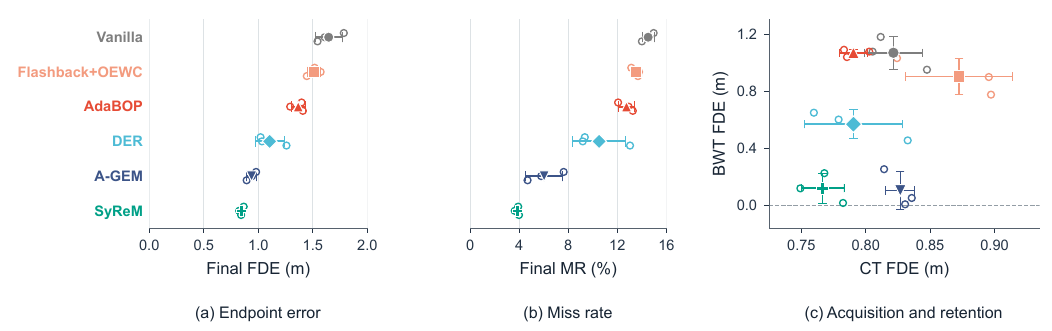}
\caption{Final FDE, final per-case MR, and FDE acquisition versus backward transfer on the reference stream. Open points denote runs, filled symbols denote means, and (c) uses the symbols of (a).}
\label{fig:results}
\end{figure*}

\section{Experimental Results}
\label{sec:experiments}
The experiments address three questions. RQ1 asks whether methods that fit incoming locations equally well also retain them equally well (Section~\ref{sec:rq1}). RQ2 asks where and when any loss of accuracy occurs (Sections~\ref{sec:rq2} and~\ref{sec:case}). RQ3 asks whether the conclusions carry over to other task orders (Section~\ref{sec:rq3}).

\subsection{RQ1: Acquisition Versus Retention}
\label{sec:rq1}
The six algorithms acquire new locations with similar accuracy but retain them very differently. In Table~\ref{tab:results}, their mean CT spans 0.766--0.872~m, whereas their final FDE spans 0.844--1.645~m, a range nearly eight times as wide. In Fig.~\ref{fig:results}(c), the methods accordingly separate mainly along the BWT axis.

\begin{table*}[!t]
\centering
\caption{Acquisition, Backward Transfer, and Final Error Over Eleven Stages}
\label{tab:results}
\begin{tabular*}{\textwidth}{@{\extracolsep{\fill}}lrrrrrr@{}}
\toprule
 & \multicolumn{3}{c}{FDE (m)} & \multicolumn{3}{c}{MR}\\
\cmidrule(lr){2-4}\cmidrule(l){5-7}
Method & CT & BWT & Final & CT (\%) & BWT (pp) & Final (\%)\\
\midrule
Vanilla & $0.821{\pm}0.023$ & $1.069{\pm}0.115$ & $1.645{\pm}0.125$ & $3.903{\pm}0.597$ & $20.376{\pm}2.930$ & $14.510{\pm}0.482$\\
Flashback+OEWC & $0.872{\pm}0.042$ & $0.902{\pm}0.128$ & $1.511{\pm}0.064$ & $5.202{\pm}1.266$ & $16.194{\pm}4.483$ & $13.527{\pm}0.342$\\
AdaBOP & $0.790{\pm}0.011$ & $1.069{\pm}0.026$ & $1.366{\pm}0.064$ & $3.004{\pm}0.097$ & $20.524{\pm}1.622$ & $12.745{\pm}0.617$\\
DER & $0.790{\pm}0.038$ & $0.569{\pm}0.101$ & $1.104{\pm}0.133$ & $3.371{\pm}0.961$ & $13.269{\pm}2.404$ & $10.519{\pm}2.178$\\
A-GEM & $0.827{\pm}0.011$ & $\mathbf{0.104}{\pm}0.131$ & $0.938{\pm}0.043$ & $4.155{\pm}0.463$ & $2.229{\pm}3.507$ & $6.033{\pm}1.485$\\
SyReM & $\mathbf{0.766}{\pm}0.017$ & $0.120{\pm}0.104$ & $\mathbf{0.844}{\pm}0.020$ & $\mathbf{2.667}{\pm}0.418$ & $\mathbf{1.491}{\pm}1.333$ & $\mathbf{3.847}{\pm}0.182$\\
\bottomrule
\multicolumn{7}{@{}l}{\footnotesize Mean $\pm$ sample standard deviation over three runs. Lower is better; bold marks the lowest mean in each column.}\\
\multicolumn{7}{@{}l}{\footnotesize MR is the per-case miss rate (Section~\ref{sec:records}).}
\end{tabular*}
\end{table*}

The common six-location prefix gives the clearest example. Vanilla and A-GEM achieve similar mean FDE immediately after each of these tasks, 0.937 and 0.956~m. After the sixth update, their mean errors on the same six locations are 1.953 and 1.072~m. Vanilla is thus 0.019~m better at acquisition but 0.881~m worse after the sixth update. Over all eleven positions, AdaBOP and DER also reach nearly identical CT (0.790~m after rounding), yet finish 0.262~m apart.

Backward transfer does not separate the two strongest methods. Over all three runs, A-GEM has the lower stage-averaged BWT in~\eqref{eq:bwt} (0.104 versus 0.120~m), whereas SyReM has the lower last-checkpoint $\mathrm{BWT}_T$ in~\eqref{eq:finalchange} (0.085 versus 0.122~m). In runs 1 and 2, which share one location sequence, the stage-averaged values are 0.029~m for A-GEM and 0.172~m for SyReM because this summary counts an intermediate spike of SyReM (Section~\ref{sec:rq2}), whereas $\mathrm{BWT}_T$ is 0.093 and 0.082~m. SyReM also has the lowest CT, final FDE (0.844~m), and final MR (3.847\%). The checkpoint matters as well. At the sixth checkpoint, A-GEM has a lower mean FDE on the first six locations than SyReM (1.072 versus 1.338~m), but SyReM's mean over runs 0 and 2 is 0.953~m.

The final-FDE ranking does not depend on the location sequence. Restricting all six methods to runs 1 and 2, which follow the same sequence for every method, leaves the order of the six final-FDE means unchanged, with 0.833~m for SyReM, 0.917~m for A-GEM, and 1.576~m for Vanilla. The MR-based retention ranking is less stable. In these two runs A-GEM has a lower MR BWT than SyReM (0.408 versus 2.239 percentage points), reversing their order in Table~\ref{tab:results}.

\begin{figure*}[t]
\centering\includegraphics[width=\textwidth]{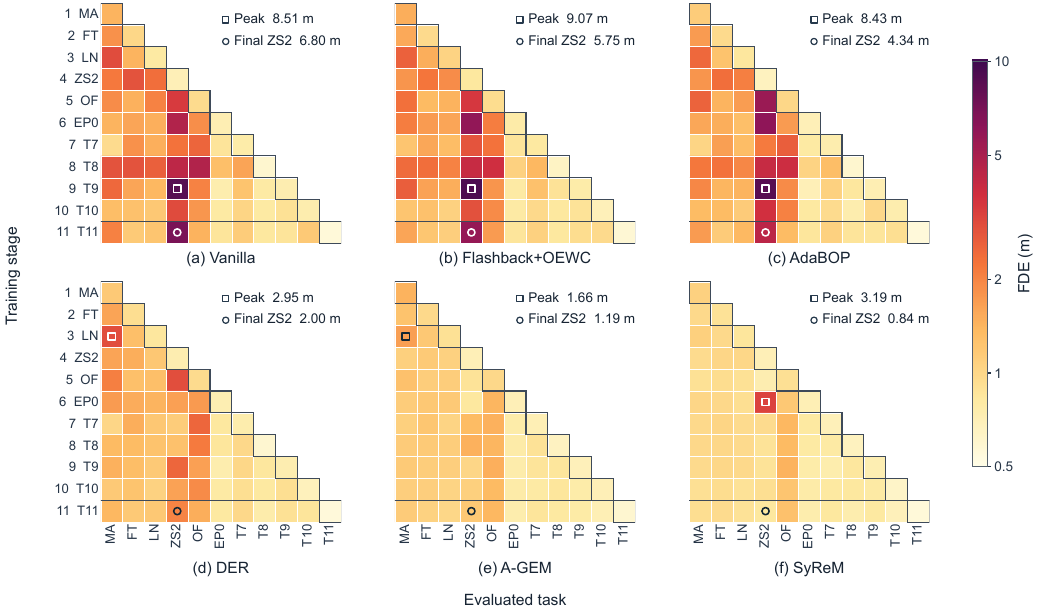}
\caption{Stage-by-task FDE after acquisition, averaged over three runs, on a common logarithmic color scale. Squares mark each method's largest cell below the diagonal and circles its final ZS2 error.}
\label{fig:staircase}
\end{figure*}
\begin{figure*}[!t]
\centering\includegraphics[width=\textwidth]{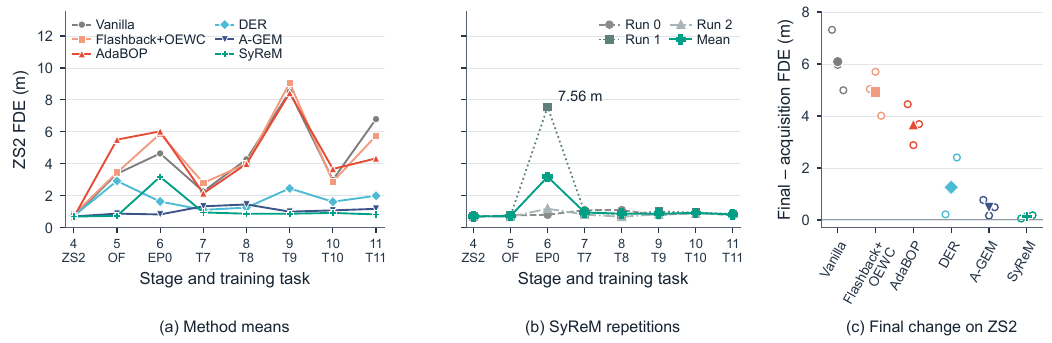}
\caption{ZS2 retention across methods, individual SyReM runs, and change in FDE from acquisition to the final checkpoint.}
\label{fig:zs2}
\end{figure*}

\subsection{RQ2: Where and When Accuracy Deteriorates}
\label{sec:rq2}
Losses concentrate on few locations and can peak before the final checkpoint. Large regressions are common only without an example buffer. In the averaged matrices of Fig.~\ref{fig:staircase}, Vanilla, Flashback+OEWC, and AdaBOP exceed their acquisition FDE by more than 1~m in 18, 14, and 17 of the 55 cells below the diagonal, compared with 6 for DER, 1 for SyReM, and none for A-GEM.

ZS2, the highway merge presented fourth, contributes most to these losses. Vanilla, A-GEM, and SyReM initially achieve nearly identical mean FDE on ZS2 (0.710, 0.709, and 0.706~m) but finish at 6.800, 1.186, and 0.836~m. ZS2 accounts for 67.2\%, 70.0\%, and 58.0\% of the net final increase, summed over the ten earlier positions, for Vanilla, Flashback+OEWC, and AdaBOP, respectively, compared with 36.5\%, 39.0\%, and 15.2\% for DER, A-GEM, and SyReM. The increase is also disproportionate in relative terms. Vanilla's final ZS2 error is 9.6 times its acquisition error, against at most 1.6 times at every other earlier position. Excluding ZS2 reduces Vanilla's final mean to 1.130~m, which remains above the corresponding means of A-GEM (0.913~m) and SyReM (0.845~m), and in runs 1 and 2 alone ZS2 still accounts for 66.7\% of Vanilla's net increase.

The largest loss can precede the final checkpoint. At stage~9, the mean ZS2 FDE reaches 8.51~m for Vanilla, 9.07~m for Flashback+OEWC, and 8.43~m for AdaBOP, above the final values of all three (Fig.~\ref{fig:zs2}(a)). These errors are close to the ZS2 errors of the same methods before ZS2 was learned, 9.1--9.8~m at stage~3, so nearly all of the accuracy gained on ZS2 is temporarily lost. Individual runs reveal a second pattern. SyReM's mean ZS2 error rises from 0.739~m at stage~5 to 3.190~m at stage~6 and falls to 0.960~m at stage~7, but the three stage-6 errors (0.813, 7.561, and 1.195~m) show that one run accounts for most of the spike (Fig.~\ref{fig:zs2}(b)). The same run produces the stage-6 reversal between A-GEM and SyReM noted above; its mean FDE on the first six locations at that checkpoint is 2.109~m, against 0.891 and 1.015~m in the other two runs of SyReM. A final-stage comparison would miss this interval of poor performance, whereas a mean-only timeline would suggest that all three runs experienced it.

A fixed set of locations gives the same ordering. We follow the first three tasks (MA, FT, and LN) from stage~3 onward. The three-run mean FDE on this fixed set ranges from 1.254 to 2.753~m for Vanilla, from 1.067 to 1.246~m for A-GEM, and from 0.917 to 0.993~m for SyReM, a spread of 1.50, 0.18, and 0.08~m. Because the tested set never changes, these trends do not arise from new locations entering the average, and the ordering of the three methods does not depend on ZS2.

\begin{figure*}[!t]
\centering\includegraphics[width=\textwidth,height=.83\textheight,keepaspectratio]{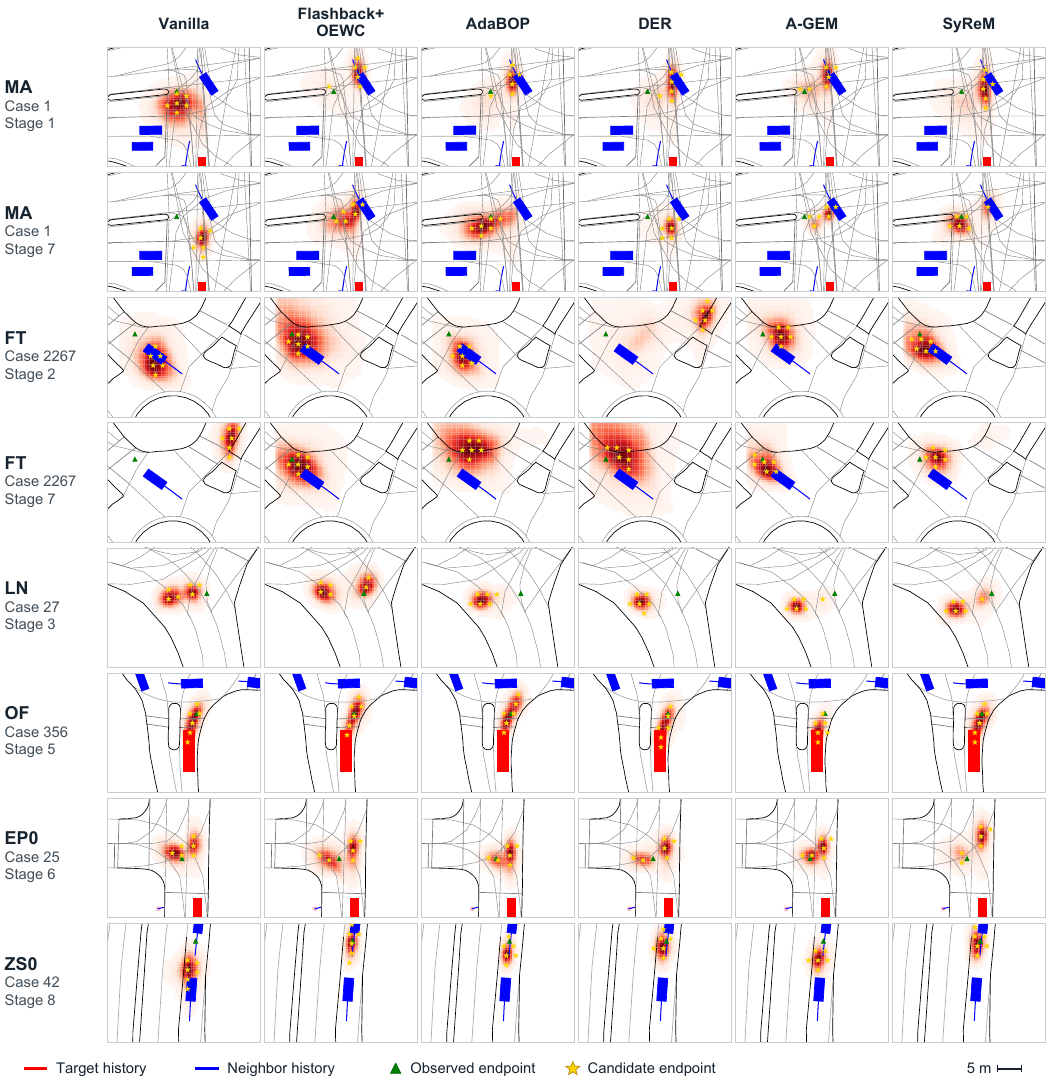}
\caption{Endpoint forecasts for six scenes. MA and FT are revisited after stage~7 with the same input and observed endpoint.}
\label{fig:case_study}
\end{figure*}

\subsection{Matched Scenes Across Checkpoints}
\label{sec:case}
Fig.~\ref{fig:case_study} compares the six methods on six scenes selected for illustration, two of which appear after two different stages. Within each pair, road geometry, vehicle history, and the observed endpoint stay fixed, so a change between panels reflects a change in the predicted endpoints for the same input. Gold stars mark the six candidate endpoints, the green triangle marks the observed endpoint, and the shading shows the predicted endpoint score field. The four scenes shown once compare the methods at a single checkpoint. The ZS0 scene appears after stage~8, where ZS0 is presented in 16 of the 18 runs (Section~\ref{sec:records}).

In MA case~1, Vanilla's closest candidate moves from about 0.5~m to 5.6~m from the observed endpoint between stages 1 and 7, although its mean MA error falls from 1.42 to 0.96~m. On the same scene, A-GEM remains near 1.1~m after both stages, whereas SyReM moves from 4.6 to 1.0~m. In FT case~2267, the closest Vanilla candidate moves from 5.0 to 18.8~m between stages 2 and 7, while DER moves in the opposite direction, from 19.0 to 2.4~m. Later updates can thus either lose or recover a candidate near the observed endpoint.

\begin{figure*}[!t]
\centering\includegraphics[width=\textwidth]{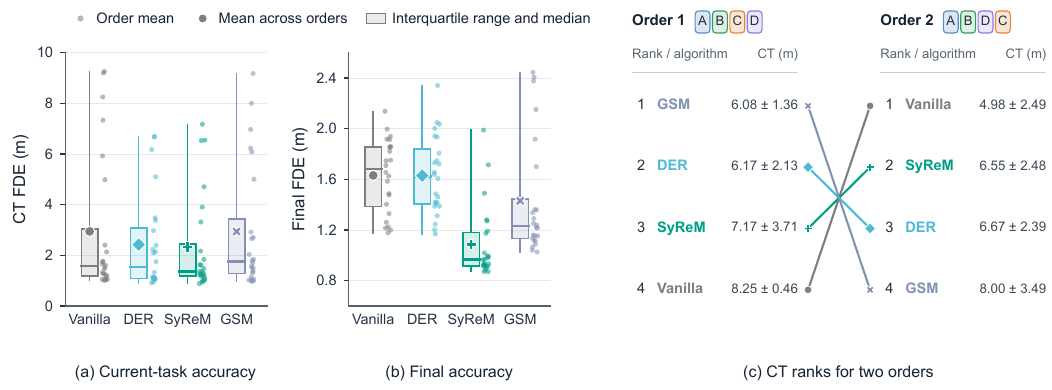}
\caption{Current-task and final FDE across 24 task orders, with CT ranks (mean $\pm$ SD over three runs) for two orders differing only in the last two groups~\cite{taskorder}.}
\label{fig:order}
\end{figure*}

\subsection{RQ3: Sensitivity to Task Presentation Order}
\label{sec:rq3}
Final error identifies the same leading method in almost every task order, whereas acquisition and backward transfer do not. SyReM attains the lowest final mean in 22 of the 24 orders of the four-group experiment (Table~\ref{tab:order_results}), although its own order means range from 0.871 to 1.988~m. Vanilla, DER, SyReM, and GSM achieve the lowest CT in 3, 9, 9, and 3 orders, and the lowest BWT in 5, 0, 12, and 7 orders, respectively. A one-way random-effects decomposition of the 288 runs separates the two sources of variation. For final FDE, runs vary more than orders: the order standard deviation is 0.15--0.34~m across methods, against 0.32--0.55~m between runs, which account for 67\%--88\% of the variance. For CT, the order dominates ($F(23,48)=6.1$--$16.9$).

\begin{table}[!t]
\centering
\caption{FDE Across the 24 Orders of the Four Road-Layout Groups}
\label{tab:order_results}
\footnotesize\setlength{\tabcolsep}{2.8pt}
\begin{tabular*}{\columnwidth}{@{\extracolsep{\fill}}lrrrrr@{}}\toprule
& \multicolumn{4}{c}{FDE (m)} & Lowest\\
\cmidrule(lr){2-5}
Method & CT & BWT & Final & Final range & Final\\\midrule
Vanilla & 2.943 & $-3.300$ & 1.630 & 1.178--2.137 & 0/24\\
DER & 2.421 & $-1.885$ & 1.629 & 1.169--2.341 & 0/24\\
SyReM & 2.326 & $-2.774$ & 1.084 & 0.871--1.988 & 22/24\\
GSM & 2.941 & $-3.328$ & 1.430 & 1.026--2.444 & 2/24\\\bottomrule
\end{tabular*}
\par\smallskip\parbox{\columnwidth}{\footnotesize Means over 24 orders with three runs each; Final range spans the order means.}
\end{table}

The first stage dominates CT and BWT in this experiment. Across the 72 runs that begin with urban merging, the first-task acquisition error averages 21.52~m, and the same group has a mean error of 0.992~m at the last checkpoint. In~\eqref{eq:bwt}, the reference $R_{1,1}$ enters every later stage, with a weight of $11/18$ for $T=4$, compared with $5/18$ and $1/9$ for the next two diagonal entries. A large initial error therefore drives BWT strongly negative. Excluding the first stage changes both summaries. Averaged over stages 2--4, CT becomes 1.29, 1.34, 1.17, and 1.49~m for Vanilla, DER, SyReM, and GSM, and BWT computed on the same stages becomes 0.30, 0.35, $-0.24$, and $-0.24$~m. The large negative values in Table~\ref{tab:order_results} thus record recovery from a poor first fit, and Vanilla and DER show net forgetting once that fit is removed. Even on stages 2--4, the method with the lowest CT changes with the order (5, 8, 9, and 2 orders, respectively), and SyReM has the lowest BWT in 14 orders.

Run-to-run variation on the first task can also create apparent order effects. The four CT means appear in reverse rank order for A--B--C--D and A--B--D--C (Fig.~\ref{fig:order}(c)), but the runs of these two orders already differ on their common first task. For Vanilla, the mean FDE on A is 28.81~m in the first set of runs and 15.92~m in the second, whereas the acquisition FDE averaged over the remaining three stages is much closer (1.40 and 1.34~m). The reversal thus reflects the first-task runs rather than the exchange of C and D. The first-stage fit likewise explains why GSM has the most negative mean BWT in Table~\ref{tab:order_results}. On stages 2--4, GSM and SyReM have equal BWT ($-0.24$~m), and SyReM has the smaller final error; recovery from a poor initial fit is not better retention.

\section{Discussion}
\label{sec:discussion}
For a forecasting system updated across a road network, the final average answers one operational question: how accurate is the model after the last update? A regression at a previously learned location matters while the model is in service, even if a later update restores accuracy. In the default stream, Vanilla's mean ZS2 error exceeds 8~m at stage~9, more than at the final checkpoint, and a final-model evaluation would not register this interval. Re-testing a fixed panel of earlier scenes at every update, as the stage--task matrix does, exposes such intervals and can serve as an acceptance check before an updated model is released to vehicles. Recent work on driving policies builds in comparable checks: ContinualDrive anchors a release verdict to the planner in service~\cite{continualdrive}, DriveSurgeon discards weight edits that fail a retention test on routine routes~\cite{drivesurgeon}, and self-regulated online adaptation consults past trajectory errors before it commits an update~\cite{selfreg}.

With at most 1,000 stored examples, fewer than 0.5\% of the training cases, A-GEM and SyReM keep the averaged error at every earlier position within 1~m of its acquisition value at all checkpoints, with the single exception of the stage-6 ZS2 spike of SyReM. DER, which also stores examples, exceeds this margin in 6 cells, and the methods without stored examples in 14 to 18. Stored examples are not free. They raise storage and privacy questions, and replay adds training exposure, so a cost-aware comparison requires memory in bytes and update time in addition to the example count.

The location-level results suggest where monitoring matters most. ZS2 is the only location with a large share of fast traffic (Fig.~\ref{fig:distribution}), and at a 3-s horizon a fast vehicle travels farther, so an endpoint error of the same relative size covers more distance. Its relative increase under Vanilla (9.6 times the acquisition error) is nonetheless far larger than at any other position, so speed scale alone does not explain it. For the methods without a buffer, its error already rises severalfold after the slower OF and EP0 are learned (Fig.~\ref{fig:zs2}(a)). Errors stratified by speed and controlled transitions between fast and slow locations would separate an effect of the speed regime from an effect of the locations that follow ZS2.

\section{Conclusion}
\label{sec:conclusion}
This paper presented CURB, a benchmark for continual vehicle motion forecasting. CURB fixes a reference stream of eleven locations from the INTERACTION dataset, a common UQnet predictor, and an evaluator that re-tests every learned location after each update. Its four modules separate the data stream, base predictor, CL algorithm, and evaluator, so that one module can change while the others stay fixed. Benchmarking six algorithms on CURB showed that they acquired new locations with similar accuracy but differed widely in retention, and that their losses concentrated at a highway merge whose error peaked before the final checkpoint. Backward transfer did not separate the two strongest methods, and one SyReM run showed an intermediate error spike followed by recovery. Across all 24 orders of four road-layout groups, final error identified the same leading method in 22 orders and varied more between runs than between orders, whereas acquisition and backward transfer depended on the order and on the first-stage fit. CURB therefore reports a continual forecaster by its stage--task matrix, its largest per-location and intermediate regressions, and its dispersion across runs and orders, alongside the final average. New predictors, algorithms, and location streams can be evaluated under the same protocol.

\end{document}